\documentclass[11pt]{article}

\usepackage[final]{acl}

\usepackage{times}
\usepackage{latexsym}

\usepackage[T1]{fontenc}

\usepackage[utf8]{inputenc}

\usepackage{microtype}

\usepackage{inconsolata}

\usepackage{graphicx}

\usepackage{booktabs}
\usepackage{tabularx}
\usepackage{multirow} 
\usepackage[most]{tcolorbox}
\usepackage{xurl} %
\usepackage{float}
\usepackage{cuted}

\title{Toward LLM-PROMs: Reconstructing Standardized Vision Health Questionnaire Scores from Open-Ended Human-AI Dialogues
\thanks{This research has been funded by the Federal Ministry of Research, Technology and Space of Germany (BMFTR) and the state of North Rhine-Westphalia as part of the Lamarr Institute for Machine Learning and Artificial Intelligence. R.S. and J.H.T. jointly supervised this work.}
}

\author{
 \textbf{Tobias Schneider\textsuperscript{1,2}},
 \textbf{Corinna Schmalohr\textsuperscript{1,3}},
 \textbf{Lorenz Sparrenberg\textsuperscript{2}},\\
 \textbf{Jan Henrik Terheyden\textsuperscript{3}},
 \textbf{Rafet Sifa\textsuperscript{1,2}}
\\
\\
 \textsuperscript{1}Fraunhofer IAIS,
 \textsuperscript{2}University of Bonn,
 \textsuperscript{3}University Hospital Bonn
}

\begin{document}
\maketitle

\begin{abstract}
Patient-reported outcome measures (PROMs) capture the patient's perspective on their health, but their repetitive, static questionnaire format burdens patients and limits compliance. We investigate LLM-PROMs, where an LLM conducts a free-form, personalized interview in place of fixed questionnaire items, and study whether standardized PROM scores can be reconstructed from the resulting dialogue. Focusing on the NEI VFQ-25 vision-related quality-of-life questionnaire, we collect a novel dataset of 522 chatbot interviews paired with the reference questionnaire, and train regression models on frozen text-embedding representations of the dialogue to predict the composite score. We systematically compare 15 embedding models, five task instruction configurations, two regression architectures, and varying training set sizes. The strongest embedding model reaches a Pearson correlation of 0.79 at a mean absolute error of 5.98 on the 0--100 scale, with well-scaled, unbiased predictions and near-optimal performance from as few as 100 training samples. Our component-wise analysis shows that the choice of embedding model matters most, that task instructions can substantially optimize the embedding space, and that simple mean pooling suffices for the regression model. These results provide first evidence that LLM-PROMs are feasible and offer practical guidance for extending the approach to other questionnaires and domains.
\end{abstract}

\section{Introduction}

In healthcare, patient-reported outcome measures (PROMs) are instruments that allow patients to quantify their own health status~\citep{sipma2023facing}. They provide a quantitative measure of patients' perception of their health over time, facilitating communication between patients and physicians and guiding clinical decision-making and research towards patient-centered outcomes \citep{churruca2021patient, mohamed2025understanding}.

PROMs typically take the form of static questionnaires with scales assessing health-related quality of life, specific symptoms, or health behaviours. A wide range of clinically validated PROM questionnaires exist for different health domains, from PROMs for the general health-related quality of life (SF-36), depression (PHQ-9), or specialized applications such as for vision-related quality of life (NEI VFQ-25) \citep{liu2024selecting}, each coming with a composite scoring system that aggregates individual item responses into interpretable subscale and overall scores.
Although PROMs are widely acknowledged as a key component for incorporating the patient perspective into clinical decisions \citep{churruca2021patient}, their consistent use in practice is hindered by patient compliance: filling out questionnaires is often experienced as tedious, particularly when the same PROM must be completed repeatedly over the course of a longitudinal treatment \citep{sipma2023facing}.

Large language models (LLMs) offer a new opportunity in this space. By conducting the patient interview themselves, LLMs can adapt questions to the individual patient's situation and probe further into topics relevant to them, which would be difficult to realize with a fixed questionnaire. Realizing such an LLM-based PROM, however, requires a standardized interpretation approach that can map free-form dialogue back onto the composite scores established in the medical community~\citep{llm_prom_journal_paper}.

Here, we propose a framework for an LLM-PROM targeting the NEI VFQ-25 (National Eye Institute Visual Function Questionnaire), a specialized survey used to measure vision-related quality of life \citep{nei_vfq_25}. It evaluates how eye conditions affect daily activities, mental health, and social functioning through 12 subscale scores (e.g., general health, ocular pain, near activities, color vision) and an overall composite score, which aggregates all vision-targeted subscales.
The composite scores range from 0 to 100, with higher scores indicating better vision-related functioning.

To this end, we conducted LLM-guided interviews and collected a novel dataset~\citep{tobias_schneider_2026_24397647} of 522 free-form dialogues, each paired with a completed reference NEI VFQ-25
questionnaire.
We then trained regression models on top of frozen text-embedding representations of the free dialogue to directly reconstruct standardized NEI VFQ-25 scores, without being constrained to the questionnaire's predefined items.

We systematically compared 15 embedding models and five task instruction configurations, and examined the influence of regression architecture and training set size, achieving a Pearson correlation of 0.79 at a mean absolute error of 5.98 on the 0--100 scale. To our knowledge, we are the first to demonstrate that LLM-PROMs are feasible, and our findings offer guidance for developing LLM-PROMs in other medical domains as well.

\section{Related Work}
\label{sec:related-work}

Existing applications of LLMs to PROMs fall into a small number of distinct strands, each addressing a different part of the PROM pipeline, including instrument design, post-hoc analysis of free text, and conversational administration, none of which reconstructs a standardized score from an open-ended interview.

One strand of research uses LLMs to help design or extend PROM instruments. \citet{trojacka2025insilico} used LLM-generated questionnaires and synthetic patient profiles to pre-validate a cataract-surgery PROM before real-patient testing. \citet{ispor2025eq5d} used GPT-4o to propose new EQ-5D dimensions from patients' free-text descriptions, with dimensions matching qualitative analysis with substantial agreement. Both refine an instrument's structure rather than replacing it, with the resulting questionnaire relying on a fixed set of items once implemented.

A second strand applies LLMs downstream of collection, to summarize or extract information from PROM-related or self-reported free text: summarizing structured symptom questionnaires into clinical notes \citep{marengo2024benchmarking}, extracting specific symptoms from clinical notes \citep{patel2025large}, classifying themes in PROM comment fields \citep{linton2025weakly}, and earlier non-LLM sentiment or topic analysis of patient comments and satisfaction narratives \citep{greaves2013use,gallan2022beyond,young2024qualitative}. These confirm that free text carries clinically meaningful signal, but treat it as a supplementary field rather than the source of the standardized score itself.

The idea of an LLM conducting the interview and inferring PROM scores directly from dialogue is still very young. \citet{llm_prom_journal_paper} and \citet{probot_vision_paper} outline this direction conceptually, without a trained interpreter model or real patient data. \citet{chen2024chat} go further with Chat-ePRO, a ChatGPT-based agent that converses with patients and automatically extracts structured PRO data from the dialogue, piloted at a hospital with higher response rates than form-based alternatives. Even here, though, the dialogue is generated from and mapped back onto the fixed items of an existing PRO form. Thus, the LLM makes administration conversational, but does not derive a score from dialogue that is free of the questionnaire's item structure.

To our knowledge, no existing study reconstructs standardized PROM scores from a complete, open-ended LLM-guided interview that is not constrained to the questionnaire's predefined items. This is the gap our work addresses.

\section{Methodology}

\subsection{Data Collection}

As a first step toward validating LLM-PROMs, we evaluate their feasibility outside a clinical environment, before future deployment in a clinical trial.
We recruited participants via a commercial survey research provider.
We restricted eligibility to participants of at least 18 years of age with fluent German, who reported some form of visual impairment.
The participant information and consent declaration shown before the survey are summarized in Appendix~\ref{sec:appendix_consent}.

For data collection we designed surveys that cover the full NEI VFQ-25 questionnaire in German~\citep{nei_vfq_25,nei_vfq_german}, demographic questions and free-form text data.
In a preliminary survey, the free-text component follows the per-subscale format of the PRObot framework~\citep{probot_vision_paper}, with 13 static questions covering the twelve NEI VFQ-25 subscales and one additional question on general mobility, absent from NEI VFQ-25 but measured by other vision-specific PROMs~\citep{ivi_prom}.
The free-text component is intended to be structurally similar to the reference questionnaire, while taking the first step toward free-text processing.
This survey was used to design our LLM-PROM framework and to fix its configuration prior to the main survey.
For the main survey a chatbot was used, powered by an LLM that tailors its questions to each participant based on the active chat history.
Specifically, we employed GPT-4o-mini~\citep{gpt4o_mini}, prioritizing fast inference to ensure smooth, low-latency interaction with the chatbot interface.
We used the snapshot \texttt{gpt-4o-mini-2024-07-18} with default sampling parameters (temperature~1, top-$p$~1).
The final dataset was collected between December 2025 and March 2026 from a newly recruited cohort, to which the pre-specified framework was applied without further changes.

\subsection{Chatbot}\label{sec:chatbot}

The chatbot is controlled by a German system prompt, which instructs it to conduct an interview of 15 questions in total. The full system prompt is provided in Appendix~\ref{sec:appendix_prompts}, together with an example dialogue excerpt (Appendix~\ref{sec:appendix_exampleDialoge}).
The questions cover three areas oriented at the NEI VFQ-25: functional consequences for vision-dependent activities, social and emotional consequences, and general ocular symptoms.
The interview opens by establishing the vision-dependent activities relevant to the individual, such as occupation, hobbies and daily life, and then moves on to the reported difficulties as well as their severity and frequency.
Throughout, the chatbot is instructed to personalize its questions using the information provided over the course of the conversation.
The questions are open-ended, requiring participants to answer in their own words rather than selecting from a fixed set of options, and are designed to elicit quantitative information about the reported difficulties in text form, while excluding closed response formats such as yes/no or numerical scales.

\subsection{Dataset}\label{subsec:dataset}
Since participation is compensated, participants may be tempted to rush through the survey or fabricate responses.
For this reason, we performed a thorough manual analysis to retain a high-quality dataset from the 764 initially collected samples.
Strict rules were applied, filtering out samples with an implausible age above 100 years (1) or a survey duration below 10 minutes (165).
The threshold was derived from trial runs, in which any completion time below this proved unrealistic for participants reading the instructions carefully and answering thoughtfully, as is crucial for consistent measurements.
Additionally, cases in which the chat was cancelled before all 15 questions had been answered were removed (9).
Based on the remaining samples we performed a manual quality analysis by cross-referencing the free-text and questionnaire responses.
We identified and removed samples that contained severe contradictions, such as reporting no ocular pain in the questionnaire while describing severe eye pain in the free-text responses (67).
After pre-processing, 522 samples are retained.
Participant demographics are reported in Appendix~\ref{sec:appendix_demographics}.

Each dialogue consists of 15 QA pairs, in which participants answer open-ended questions in brief free text, with a median of 6 words (IQR 3--11) per answer and 107 words (IQR 67--162) across all answers of a dialogue.
The observed composite scores concentrate in the upper range of the scale (median 86.5, IQR 75.0--92.8), with 2.1\% of participants below 50 and no ceiling or floor effect on the composite score.
The full distribution is shown in Appendix~\ref{sec:appendix_distribution}.

\subsection{Embedding Model Selection}

The backbone of our method is text embedding models, which transform written text into meaningful vector representations that can be used for various downstream tasks~\citep{sbert}.
The massive text embedding benchmark (MTEB) by \citet{mteb} aims to thoroughly measure the performance of these models across different tasks, datasets and languages.
To restrict the set of evaluated embedding models to strong candidates, we use the MTEB to identify models worth exploring.
We inspect the MTEB metrics most relevant to our use case: the Semantic Textual Similarity (STS) and Classification scores, plus the overall average across all tasks to capture generally strong models.
Both selected tasks favor smooth, well-organized embedding spaces, with STS being a regression task itself, which makes them good indicators for our setting.
MTEB provides domain- and language-specific leaderboards, from which we consider German, European, Multilingual and Medical most relevant to our setting.

The leaderboard results were downloaded on 10 July 2026, covering 392 models in total.
Each model is ranked by the metrics described above and retained if it is within the top 5\% of at least one leaderboard.
We then further reduce the selection of candidate models to a representative subset matching our evaluation budget:
models are excluded if they are only accessible via an external API, restricted to predefined tasks, larger than 14B parameters, or superseded by a newer release. 
To reduce over-representation of model families, only up to two size variants (smallest and largest qualifying model) are kept, and if a fine-tuned variant as well as its parent both qualify, the model with broader leaderboard coverage is kept.
In total, this yields a diverse selection of 15 models spanning the base models Qwen3, Gemma3, Mistral 7B, XLM-RoBERTa, Qwen2 and Llama 3.1, with sizes ranging from 80M to 14B parameters.
Appendix~\ref{sec:appendix_text_embedding_models} specifies the exact checkpoints and the shortened model names used throughout.

\subsection{Task Instructions}
The recent trend towards instruction-tuned text embedding models shows promise in improving the application of embedding models to new tasks or domains such as medicine~\citep{task_instructions}. 
As our work transfers existing models to a new medical task, this makes the evaluation of task instructions highly relevant.
Therefore, each text embedding model is evaluated in conjunction with the instructions defined in Table~\ref{tab:task_instructions}.

\begin{table}[h]
\centering
\begin{tabularx}{\columnwidth}{@{}rX@{}}
\toprule
\textbf{Label} & \textbf{Task Instruction} \\
\midrule
NO & \textit{(no task instruction)} \\
EN1 & Given a patient's answer to a vision-related question, encode the degree of visual impairment for scoring. \\
EN2 & Given patient chat messages, represent the overall eye-health severity for scoring. \\
GER1 & Stelle anhand der Antwort eines Patienten auf eine Frage den Schweregrad seiner Augengesundheit zur Bewertung dar. \\
GER2 & Bewerte anhand der Patientenantwort den Schweregrad der Sehbeeinträchtigung. \\
\bottomrule
\end{tabularx}
\caption{Selection of task instructions.} 
\label{tab:task_instructions}
\end{table}

\emph{NO} represents using no instruction, while \emph{EN1} and \emph{GER1} provide a more verbose task description in English (EN) and German (GER) respectively, and \emph{EN2} and \emph{GER2} offer more compact variants with variations in wording.
This selection of instructions aims to provide insights into the impact of instructions on regression performance and the role of their language and wording.

\subsection{Regression Models}

Realizing the interpreter component of the PRObot framework~\citep{probot_vision_paper}, we train neural network regression models on top of frozen text embedding models, considering two architectures.
The inputs to the regression models are the embeddings of each of the 15 question-answer (QA) pairs extracted from the dialogue, which are formatted as question-answer strings, with the exact format and further details given in Appendix~\ref{sec:appendix_implementation}.
The target value is the NEI VFQ-25 composite score of the same individual, calculated using the scoring method by \citet{nei_vfq_25}.

As a simple baseline we employ mean pooling followed by a multilayer perceptron (MLP) prediction head.
To probe if more complex architectures improve signal extraction, it is compared to attention pooling with a prior MLP encoding head using shared weights across all QA pairs.
All MLPs in both architectures use a single hidden layer.
While attention pooling enables the model to weight the embeddings of different QA pairs with respect to their relevance to the regression task, the prior MLP encoding head allows the model to transform the embeddings before pooling, to focus on specific dimensions.
In the following this architecture will be referred to as MLP-Attn.

\subsection{Experimental Setup}\label{subsec:experimental_setup}

To assess the impact of each component in our framework, we perform a combinatorial sweep over the 15 text embedding models, five instruction configurations and both regression architectures.

Due to the limited data availability, using a single isolated test set would lead to a high-variance estimate of generalization performance.
To reduce this variance we require more samples for evaluation.
Using regular K-fold cross validation would lead to selection bias, as the samples that are used for performance evaluation are also seen during model selection~\citep{model_selection_bias}.
To solve this, we utilize a repeated nested cross-validation protocol~\citep{nested_cv,repeated_nested_cv}, which uses an outer K-fold to separate test data and an inner K-fold on the remaining data for model training, hyperparameter tuning and early stopping.
We use $K=5$ folds for both the inner and outer cross-validation loops, and repeat the entire nested procedure $5$ times.
This approach comes with the advantage of using all samples uniformly for evaluation, but without inducing a selection bias, which allows robust estimates of generalization performance.
As the composite score is imbalanced towards higher values, splits are stratified over five quantile bins to preserve its distribution across folds.
Within each outer fold, the predictions of all five inner-fold models with the selected configuration are averaged to construct an ensemble prediction,
reducing sensitivity to any particular training split~\citep{cv_ensemble}.

As our experiment involves a search across many components, running a large hyperparameter search for each inner fold is not feasible.
A compact search grid also reduces the risk of over-fitting to noise in model selection~\citep{model_selection_bias}.
To allocate our compute resources efficiently, we chose to do an experiment on the preliminary survey ($n=492$) to select fair hyperparameters that achieve stable results across all evaluated embedding models, with the full search space given in Appendix~\ref{sec:appendix_hp_search}.
As this survey was collected from a separate cohort, the hyperparameters are fixed without using any of the data the framework is evaluated on.
We found that some parameters can be fixed to a value while maintaining (near) optimal performance across all embedding models. 
Specifically, we train the regression models with the mean squared error loss, using the Adam optimizer with a learning rate of 5e-3, dropout of 0.3, batch size of 16 and an early stopping patience of 25 epochs.
GELU activation functions are used throughout, except for the final prediction layer, which uses identity to allow predictions in the target 0--100 range.
However, for the hidden dimension sizes no single value is preferable across all embedding models.
We sweep the hidden sizes 256, 128, 64 for the prediction head, and for the MLP-Attn architecture also the encoding head hidden sizes 256, 128 for each inner fold to enable a fair comparison of the embedding models.
Unless stated otherwise, all reported results in the following are computed on the test folds, using the per-fold configurations (instruction, architecture, hyperparameters) 
selected by Pearson correlation on the inner validation folds.
Appendix~\ref{sec:appendix_validation} compares the inner validation performance against the outer test performance.
The computational budget of all experiments is given in Appendix~\ref{sec:appendix_compute}.

We compare configurations with paired tests on the shared outer folds, using the corrected repeated k-fold cross-validation t-test~\citep{bouckaert2004evaluating} to account for overlapping training sets (Table~\ref{tab:results}), and a Wilcoxon signed-rank test over the 15 embedding models for effects averaged over all models (Table~\ref{tab:prompt-summary}).
All p-values are Holm-corrected within each family of comparisons, at a significance level of 0.05.

\section{Results}

\begin{table*}[htbp]
  \centering
  \begin{tabular}{lccc}
    \toprule
    Model & Pearson & Spearman & MAE \\
    \midrule
    KaLM-Gemma3-12B & $0.7937 \pm 0.0280$\phantom{$^{*}$} & $0.8034 \pm 0.0263$\phantom{$^{*}$} & $5.9835 \pm 0.4311$\phantom{$^{*}$} \\
    Qwen3-Emb-8B & $0.7906 \pm 0.0297$\phantom{$^{*}$} & $0.7951 \pm 0.0277$\phantom{$^{*}$} & $5.9909 \pm 0.4952$\phantom{$^{*}$} \\
    Linq-Mistral & $0.7893 \pm 0.0269$\phantom{$^{*}$} & $0.7979 \pm 0.0259$\phantom{$^{*}$} & $6.0720 \pm 0.4723$\phantom{$^{*}$} \\
    GTE-Qwen2-7B & $0.7890 \pm 0.0279$\phantom{$^{*}$} & $0.7978 \pm 0.0232$\phantom{$^{*}$} & $6.1279 \pm 0.4896$\phantom{$^{*}$} \\
    SFR-Emb-2 & $0.7885 \pm 0.0254$\phantom{$^{*}$} & $0.7955 \pm 0.0241$\phantom{$^{*}$} & $6.1607 \pm 0.5185$\phantom{$^{*}$} \\
    Qwen3-Emb-4B & $0.7884 \pm 0.0288$\phantom{$^{*}$} & $0.7987 \pm 0.0275$\phantom{$^{*}$} & $6.0885 \pm 0.4827$\phantom{$^{*}$} \\
    Llama-Nemotron-8B & $0.7828 \pm 0.0317$\phantom{$^{*}$} & $0.7967 \pm 0.0252$\phantom{$^{*}$} & $6.0991 \pm 0.4749$\phantom{$^{*}$} \\
    BOOM-4B & $0.7808 \pm 0.0296$\phantom{$^{*}$} & $0.7850 \pm 0.0286$\phantom{$^{*}$} & $6.2464 \pm 0.5436$\phantom{$^{*}$} \\
    F2LLM-v2-14B & $0.7782 \pm 0.0302$\phantom{$^{*}$} & $0.7883 \pm 0.0287$\phantom{$^{*}$} & $6.2320 \pm 0.4404$\phantom{$^{*}$} \\
    Harrier-0.6B & $0.7740 \pm 0.0354$\phantom{$^{*}$} & $0.7821 \pm 0.0333$\phantom{$^{*}$} & $6.2270 \pm 0.4735$\phantom{$^{*}$} \\
    GTE-Qwen2-1.5B & $0.7712 \pm 0.0321$\phantom{$^{*}$} & $0.7796 \pm 0.0309$\phantom{$^{*}$} & $6.2122 \pm 0.5575$\phantom{$^{*}$} \\
    mE5-large & $0.7692 \pm 0.0318$\phantom{$^{*}$} & $0.7794 \pm 0.0271$\phantom{$^{*}$} & $6.3649 \pm 0.4460$\phantom{$^{*}$} \\
    bilingual-large & $0.7630 \pm 0.0355$\phantom{$^{*}$} & $0.7724 \pm 0.0260$\phantom{$^{*}$} & $6.4814 \pm 0.4063$\phantom{$^{*}$} \\
    mpnet-STS & $0.6923 \pm 0.0510$$^{*}$ & $0.7132 \pm 0.0457$$^{*}$ & $7.3120 \pm 0.5222$$^{*}$ \\
    F2LLM-v2-80M & $0.6266 \pm 0.0482$$^{*}$ & $0.6506 \pm 0.0379$$^{*}$ & $7.8047 \pm 0.5170$$^{*}$ \\
    \bottomrule
  \end{tabular}
  \caption{Predictive performance of evaluated embedding models, sorted by Pearson correlation. 
  Values marked with $^{*}$ show a statistically significant difference to the best model. Model cards and references are given in Table~\ref{tab:models}.}
  \label{tab:results}
\end{table*}

\subsection{Text Embedding Models}\label{subsec:text_embedding_models}

Table~\ref{tab:results} reports the predictive performance of all evaluated text embedding models.
The strongest model (KaLM-Gemma3-12B) reaches a Pearson correlation of 0.79 at a mean absolute error (MAE) of 5.98 on the 0--100 composite scale, while the weakest model only achieves a correlation of 0.63.
Among the strongest models, Spearman and Pearson are nearly identical, indicating that these models recover the composite score in rank and on a linear scale.
For weaker models both metrics decline, but Pearson drops slightly faster than Spearman.
The MAE follows a similar trend, rising to 7.8 for the weakest models.
For reference, constantly predicting the global mean composite score yields an MAE of 10.41.

Qwen3-Emb-4B matches its 8B counterpart and performs on par with the larger F2LLM-v2-14B.
Even Harrier-0.6B is not significantly worse than the best model, while the smallest model, F2LLM-v2-80M, is the weakest by far.
This shows that a large model size is not strictly necessary for good performance, but a certain minimum size seems to be required.

The per-fold performance across the top-10 best-performing models is highly correlated, with a median pairwise correlation of 0.79:
the best models rise and fall together across folds, despite being built with different base models (Qwen3, Gemma3, Mistral 7B, Qwen2, Llama 3.1) and having large differences in model sizes ranging from 0.6B to 14B.
Beyond fold-level performance, the models also agree on individual predictions, with a median pairwise correlation of 0.95, suggesting that they mostly share the same errors.
Consequently, averaging all ten models improves the correlation only marginally (0.800 vs.\ 0.794 for the best single model).
Their high correlation suggests that the models capture the same signal and that the observed standard deviations across folds are not model-specific noise, but varying fold difficulty affecting all models alike.
The strongest models seem to converge towards a shared signal, reaching a performance ceiling that none of the 15 evaluated models can overcome, which suggests a limit of the data rather than the models.
It likely originates from noise within the human-recorded data.
As self-reported instruments, PROMs are inherently noisy, and their limited reliability sets an upper bound on the predictive correlation any model can reach.
In our case this is likely amplified by the data source, as responses were collected on a paid survey platform rather than in a clinical setting, which despite manual quality control can introduce additional noise.

Among the ten strongest embedding models, the fitted slope of observed against predicted scores sits close to unity (0.96--1.00), indicating that predictions span the full range of the target rather than shrinking toward its mean.
Together with a mean error below one point on the 0--100 scale, this confirms that the shared signal recovered by the leading models supports a well-scaled, essentially unbiased prediction, independent of their base model or size.

In paired tests, the twelve next-best models do not differ significantly from KaLM-Gemma3-12B, whereas mpnet-STS and F2LLM-v2-80M are significantly worse on all metrics (Table~\ref{tab:results}).
Overall, the results show that our LLM-PROM framework carries enough signal to allow reconstruction of the NEI VFQ-25 composite score, without being constrained to the questionnaire's predefined items.

\subsection{Regression Architecture}\label{subsec:regression}

To isolate the contribution of the regression model, we compare both architectures across all folds and embedding models.
Mean pooling reaches an average Pearson correlation of $0.7660$ and MLP-Attn $0.7622$, a difference of only $0.004$.
Notably, selecting the architecture per fold and embedding model based on the inner validation folds reaches $0.7652$, which does not outperform mean pooling.
The same applies to the hidden sizes: locking the regression side to mean pooling with a prediction head of 128 reaches $0.7664$, which slightly exceeds the $0.7660$ obtained when the hidden sizes are selected per fold (Appendix~\ref{sec:appendix_hp_selection}).
The difference between the architectures is not significant for any embedding model.
Overall, this strongly implies that MLP-Attn adds no value over simple mean pooling, and that a fixed hidden size is sufficient.

\subsection{Task Instructions}

\begin{table}[t]
  \centering
\begin{tabular}{l cc}
\toprule
Instruction & Mean Pooling & MLP-Attn \\
\midrule
  EN1 & $+2.5\%$ & $+3.1\%$ \\
  EN2 & $+2.5\%$ & $+3.2\%$ \\
  GER1 & $+2.2\%$ & $+3.0\%$ \\
  GER2 & $+2.1\%$ & $+2.9\%$ \\
\cmidrule(lr){1-3}
  \emph{Best}$_\text{instruct}$ & $+2.6\%$ & $+3.3\%$ \\
  \emph{Best} & $+3.2\%^{*}$ & $+4.0\%^{*}$ \\
\bottomrule
\end{tabular}
\caption{Mean relative improvement on Pearson Correlation using instructions vs. \emph{NO} instruction. Values marked with $^{*}$ are statistically significant improvements.}
\label{tab:prompt-summary}
\end{table}

\begin{figure}
    \centering
    \includegraphics[width=\columnwidth]{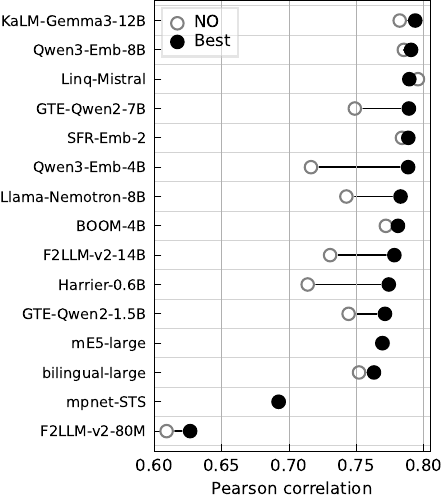}
    \caption{Mean Pearson correlation per embedding model under \emph{NO} instruction and \emph{Best}.}
    \label{fig:prompt_impact}
\end{figure}

Table~\ref{tab:prompt-summary} depicts the relative performance increase of different instruction configurations over using \emph{NO} instruction, averaged across all text embedding models, to assess whether specific instructions systematically outperform others.
Fixing one instruction across all models leads to a relative performance increase of 2.1--3.2\%.
The differences between instructions are small, especially when comparing the two instructions per language.
For both regression models, English and German instructions perform similarly, despite the dataset being in German and most instruction-tuned embedding models being trained on English instructions.
Besides locking one instruction for all models, we evaluate the \emph{Best} configuration, which picks the optimal instruction per test fold based on the inner validation fold performance.
This results in a larger performance increase of $3.2\%$ for mean pooling and $4.0\%$ for MLP-Attn, which might indicate that some embedding models prefer specific instructions.
However, \emph{Best}$_\text{instruct}$, which does not allow the selection of \emph{NO} instruction, yields no relevant improvement over locking EN2 for all models.
This suggests that the gain of \emph{Best} is primarily explained by allowing the dynamic selection of \emph{NO} instruction for individual models.
To analyze this per model, Figure~\ref{fig:prompt_impact} shows the mean Pearson correlation for each embedding model under \emph{NO} instruction and \emph{Best}.

Most models achieve a performance improvement by using instructions.
One model (mpnet-STS) does not benefit from \emph{Best}, as \emph{NO} instruction is selected for all folds during model selection, resulting in the same performance as locking \emph{NO} for all folds.
This is not surprising, as it is one of the two models that are not explicitly instruction fine-tuned.
However, bilingual-large achieves a similar performance increase as other models, without being instruction fine-tuned either.
For Linq-Mistral and mE5-large, the dynamic selection even reduces performance compared to \emph{NO}.
This suggests a need to improve the robustness of the \emph{Best} instruction selection, for example by only picking an instruction if it improves over \emph{NO} by a minimum margin.
On the other hand, five models are affected substantially by instructions (Qwen3-Emb-4B, F2LLM-v2-14B, Harrier-0.6B, GTE-Qwen2-7B, Llama-Nemotron-8B).
The largest improvement of 10.07\% can be seen for Qwen3-Emb-4B: using instructions allows it to match its 8B variant's performance, while it remains suboptimal without them.
This large gap motivates an analysis of the impact of instructions on the resulting embedding space in Section~\ref{subsec:embedding_analysis}.
No single instruction consistently improves performance across models. Instead, dynamic instruction selection (\emph{Best}) improves performance for 12 of the 15 embedding models and is crucial for some to reach competitive performance.

\subsection{Embedding Analysis}\label{subsec:embedding_analysis}

\begin{figure}[h]
    \centering
    \includegraphics[width=\linewidth]{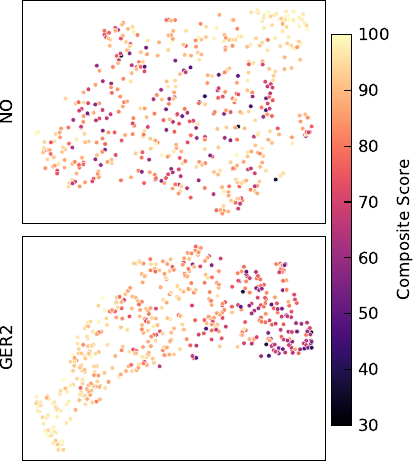}
    \caption{UMAP of mean-pooled embeddings (Qwen3-Emb-4B), colored by composite score, with \emph{NO} (top) and \emph{GER2} (bottom) instruction.}
    \label{fig:embedding_analysis}
\end{figure}

To analyze these differences, we perform a UMAP dimensionality reduction of the mean-pooled embeddings across all samples, coloring each sample by its target composite score.
Figure~\ref{fig:embedding_analysis} shows a representative analysis for Qwen3-Emb-4B with \emph{NO} and its most frequently selected instruction \emph{GER2}.

Matching the pronounced performance jump that Qwen3-Emb-4B gains from instructions, the figure reveals clear structural changes in the embedding space.
Without an instruction, the embedding space appears fairly unorganized.
Most notably, samples with a low composite score are scattered throughout.
With the \emph{GER2} instruction, it exhibits a much clearer organization, positioning samples with high and low values on opposite ends of a gradient-like structure.
Inspecting the same analysis for other models shows that strong models such as KaLM-Gemma3-12B or Qwen3-Emb-8B exhibit a similar gradient-like structure even without an instruction, where instructions only slightly improve its smoothness.
Weaker models such as F2LLM-v2-80M, on the other hand, show a similarly unorganized space as Qwen3-Emb-4B without an instruction, which instructions do not fundamentally change.

This shows that instructions have the ability to fundamentally re-shape the embedding space for a given downstream task, but whether the space is only slightly refined or completely changed depends heavily on the respective embedding model.

\subsection{Data Efficiency}\label{sec:results_data_efficiency}

\begin{figure}[h]
    \centering
    \includegraphics[width=\columnwidth]{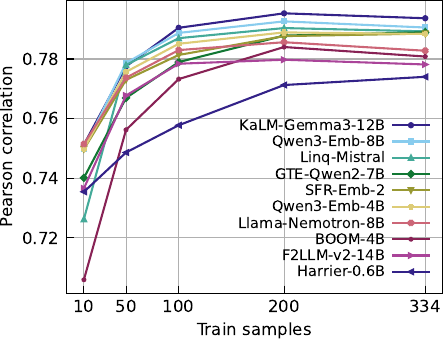}
    \caption{Mean Pearson correlation for increasing training set sizes, shown for the ten strongest text embedding models.}
    \label{fig:chatbot_sample_curve}
\end{figure}

To analyze the data efficiency of our framework, a supplementary learning curve analysis is performed, re-using the exact same folds from the main experiment.
The selected configurations for each test fold are re-used and fixed for all training set sizes, to isolate the impact of sample count and avoid another expensive grid search.
For each training set size, all embedding models are trained on the same  subset of training samples and evaluated on the full test fold.
Figure~\ref{fig:chatbot_sample_curve} shows the mean Pearson correlation for increasing numbers of training samples, restricted to the ten strongest models for visual clarity, with the full set in Appendix~\ref{sec:appendix_learning_curves}.
Surprisingly, the strongest models reach a high performance using only a fraction of the available training samples, with multiple models achieving a correlation of 0.75 from only 10 training samples.
All models still improve up to 100 samples, beyond which the returns for the strongest models diminish.
BOOM-4B starts lowest, but converges towards the remaining models as the training set grows, while Harrier-0.6B shows the smallest gains up to 100 samples and ranks last from 50 samples onward.
The five omitted models start even lower and improve up to 200 samples, beyond which they also appear nearly saturated.

These findings show that our framework is highly sample efficient when a strong embedding model is used, as these do not seem to rely on many samples for good generalization.
The UMAP analysis in Section~\ref{subsec:embedding_analysis} suggests why: their gradient-like embedding space already smoothly orders samples by composite score, so the regression model only has to anchor the mapping, while weaker models require substantially more samples to compensate for their less organized embedding space.

\subsection{Comparison with Direct LLM Score Prediction}

As another baseline, we prompt LLMs from all decoder-based model families of the embedding models to estimate the questionnaire score directly from the participant's QA pairs (Appendix~\ref{sec:appendix_llm_prompting}).
We include larger variants of up to 32B parameters to analyze whether model scale can compensate for the lack of task-specific training, as few-shot prompting has matched trained models on other prediction tasks~\citep{schneider2025churn}.
Following \citet{galatzer2023capability}, we use the in-context regression format of \citet{vacareanu2024words}, adapted to text features.

\begin{table}[t]
  \centering
  \setlength{\tabcolsep}{4.8pt}
  \begin{tabular}{clccc}
    \toprule
    $k$ & Model & Pearson & MAE & ME \\
    \midrule
    \multirow{11}{*}{0}
      & Qwen3-0.6B       & $-0.015$ & $80.45$ & $-80.12$ \\
      & Qwen3-4B         & $0.380$  & $20.88$ & $-19.67$ \\
      & Qwen3-8B         & $0.653$  & $10.59$ & $-7.96$ \\
      & Qwen3-14B        & $0.594$  & $12.25$ & $-9.74$ \\
      & Qwen3-32B        & $0.697$  & $11.01$ & $-8.86$ \\
      & Qwen2-1.5B       & $0.081$  & $14.38$ & $-8.16$ \\
      & Qwen2-7B         & $0.443$  & $16.07$ & $-13.93$ \\
      & Gemma-3-12B      & $0.699$  & $14.77$ & $-13.91$ \\
      & Gemma-3-27B      & $0.633$  & $12.28$ & $-10.01$ \\
      & Mistral-7B       & $0.540$  & $15.07$ & $-12.36$ \\
      & Llama-3.1-8B     & $0.560$  & $23.97$ & $-23.41$ \\
    \midrule
    \multirow{10}{*}{5}
      & Qwen3-0.6B       & $-0.039$ & $13.66$ & $+1.63$ \\
      & Qwen3-4B         & $0.036$  & $11.54$ & $+5.04$ \\
      & Qwen3-8B         & $0.007$  & $12.81$ & $+1.84$ \\
      & Qwen3-14B        & $0.567$  & $7.97$  & $+1.64$ \\
      & Qwen3-32B        & $0.650$  & $7.53$  & $-0.84$ \\
      & Qwen2-1.5B       & $-0.006$ & $12.55$ & $+7.38$ \\
      & Qwen2-7B         & $0.070$  & $11.06$ & $+3.90$ \\
      & Gemma-3-12B      & $0.604$  & $8.03$  & $+2.22$ \\
      & Gemma-3-27B      & $0.667$  & $9.57$  & $-5.98$ \\
      & Llama-3.1-8B     & $-0.038$ & $12.90$ & $+4.10$ \\
    \bottomrule
  \end{tabular}
  \caption{Prompting baseline with $k$ in-context examples.}
  \label{tab:prompting}
\end{table}

Table~\ref{tab:prompting} reports Pearson correlation, MAE and mean error (ME) for zero-shot ($k{=}0$) and few-shot ($k{=}5$) prompting.
Mistral-7B returns a parsable score for only 226/522 participants at $k{=}0$ and 9/522 at $k{=}5$.
Even with up to 32B parameters, the prompted models fall short of the correlation our framework achieves with a 0.6B embedding model (Table~\ref{tab:results}) in both settings.
Without examples, all models underestimate the composite score by about 8 points or more on average and achieve a worse MAE than the mean composite score baseline (MAE of 10.41).
Even among the models with a meaningful correlation ($r \geq 0.5$), most reach a slope of at most 0.80, while our framework achieves values close to 1 with the strongest embedding models, indicating that the LLM predictions are spread too widely relative to the target scores.
While Gemma-3-27B achieves a slope of 0.92, it remains poorly calibrated, underestimating the score by 10 points on average.
In-context examples reduce the offset, but do not consistently improve the slope: even the four models that retain $r \geq 0.5$ show changes from $-0.29$ to $+0.24$.
For most models, they lower the correlation.
This drop is especially severe for most smaller Qwen3 models and Llama-3.1-8B, which copy the score of an in-context example for 70--100\% of participants, reducing their correlation to near zero (Appendix~\ref{sec:appendix_llm_prompting}).
Linear rescaling could correct such offset and slope errors post hoc~\citep{sparrenberg2024correcting}.
Overall, direct prompting of the evaluated LLMs does not reach the performance of our framework and yields poorly calibrated predictions, a critical shortcoming for real-world use, as PROM scores must be interpretable on the questionnaire's scale.

\section{Conclusion}

In this work we present the first LLM-PROM framework, reconstructing standardized NEI VFQ-25 composite scores from an open-ended LLM-guided interview that is not constrained to the questionnaire's items.
We collected a novel dataset of 522 chatbot interviews, each combined with a completed reference questionnaire.

The strongest embedding model achieves a Pearson correlation of 0.79 at an MAE of 5.98 and unbiased predictions across the observed score range.
We systematically analyzed the contribution of the individual components of our framework, to share insights for transferring it to other domains and questionnaires.
A strong embedding model is essential, but the strongest models do not differ significantly and capture the same signal, regardless of base model and size.
For most of the evaluated models, the optimal observed performance is reached with a task instruction.
Selecting the instruction per model, including the option of none, significantly improves performance, while its specific wording and language are secondary.
For the regression, simple mean pooling followed by an MLP prediction head was sufficient to extract the relevant signal.
Finally, 100 training samples were sufficient for strong embedding models to reach near-optimal performance, which keeps the cost of replicating our method on a new questionnaire low, whereas direct prompting of LLMs with up to 32B parameters reaches neither comparable correlation nor calibration.

Future work will validate the framework on a clinical cohort, to establish its reliability as an instrument for longitudinal treatment.
Additionally, we plan to evaluate calibration of direct LLM predictions with few labeled samples via linear rescaling~\citep{sparrenberg2024correcting}.

\section*{Limitations}

Our dataset was collected outside a clinical setting via a paid survey platform, which likely skews toward milder, self-reported impairment than a diagnosed clinical cohort.
Since participation was compensated, participants may have been tempted to rush through the survey or fabricate responses.
We mitigate this with the filtering and manual quality analysis described in Section~\ref{subsec:dataset}.
The framework has not yet been validated on real patients.
The dataset is limited in size, though we mitigate this via repeated nested cross-validation rather than a single held-out split, as described in Section~\ref{subsec:experimental_setup}.
Chatbot interviews are isolated conversations with no access to participant history or demographics.

We only model the composite score, although the individual subscales are clinically relevant for tracking specific symptoms.
As the interview is organized into broad areas rather than the individual subscales, as described in Section~\ref{sec:chatbot}, good composite performance does not mean that each subscale can be predicted reliably.

Our comparison is restricted to open-weight embedding models of up to 14B parameters.
In clinical use, patient data will typically have to be processed on-premise, which limits model size to the hardware available at clinical institutions, although quantization can substantially reduce this footprint~\citep{sparrenberg2025llamacpp,sparrenberg2025uncertainty}.
Whether larger quantized or API-only embedding models can exceed the observed performance ceiling remains open.

Finally, participants completed the reference questionnaire before doing the chatbot interview, which may have influenced the wording of free-text responses, even though they were explicitly instructed to answer both parts independently (Appendix~\ref{sec:appendix_consent}).
We do consider this order preferable, as the reverse would risk biasing the reference scores which we use as ground truth.
In future work the order will be randomized to quantify this potential bias.

\section*{Ethical Considerations}
This study was approved by the Ethics Committee at the Medical Faculty of the Rheinische Friedrich-Wilhelms-Universität Bonn (reference number: 2024-349-BO).
All participants were adults who gave informed consent for anonymous use of their data (Appendix~\ref{sec:appendix_consent}), were informed of the interview's nature beforehand, and could withdraw at any time.
Compensation was set by the recruiting panel providers, outside of our control.
According to the survey provider it is not uniform across participants, as niche sample segments may be compensated at a higher rate.
The panel providers showed participants their reward before they decided to participate.
Data were collected anonymously and no directly identifying information was recorded.
An LLM-guided interview collects open-ended dialogue rather than bounded item responses, and may therefore capture more detailed and more sensitive information than a static questionnaire.
The chatbot was instructed not to suggest diagnoses or recommend actions.
The free-text responses were inspected during the quality analysis (Section~\ref{subsec:dataset}), where no incidentally disclosed identifying information was observed.
To reduce the risk of re-identification~\citep{deusser2025survey}, the question-answer pairs and NEI VFQ-25 composite scores are published without demographics, as approved by the Ethics Committee.
The dataset will be released upon publication (DOI: \href{https://doi.org/10.5281/zenodo.24397647}{10.5281/zenodo.24397647}).

\section*{Acknowledgements}

This work was supported by the Prototyping Grant Programme of the University of Bonn, administered by the Transfer Center enaCom and funded by the Ministry of Economic Affairs, Industry, Climate Action and Energy of the State of North Rhine-Westphalia (MWIKE) through the ESC project "U-Bo-Grow".

\bibliography{custom}

\appendix

\newcommand{\botsp}{\textbf{\textcolor{blue!50!black}{Chatbot:}}}
\newcommand{\patsp}{\textbf{\textcolor{black!70}{User:}}}
\newcommand{\transl}[1]{\textit{\textcolor{black!55}{\small #1}}}
\newcommand{\psec}[1]{\smallskip\noindent\textbf{#1}\par\nobreak}
\newcommand{\pex}[1]{#1\\}

\section{Participant Instructions and Consent}
\label{sec:appendix_consent}

Participants received a written information sheet and a consent declaration in German before entering the survey.
Both are summarized and translated below.

\paragraph{Study information.}
Participants were told that the study measures symptoms of eye conditions and the resulting quality of life using a new digital system based on a medical chatbot, motivated by the fact that quality of life has so far only been measurable through questionnaires, and that advances in language-generating and language-interpreting AI open the possibility of a more personalized and simpler measurement.
The survey was described as taking about 15 minutes and consisting of three parts: general questions on the participant's life situation, questions on vision-related quality of life and everyday visual function with predefined answer options, and free-text questions on the effects of visual function on everyday life.
Participants were informed that parts two and three may overlap in content, and were asked to answer them independently of each other, as this is essential for the analysis.
They were further informed that a portion of the questions in the third part is generated by an artificial intelligence, and were invited to raise questions or remarks about this in a free-text field at the end of the survey.

\paragraph{Risks, benefits and eligibility.}
No risks were known and none were stated.
Participants were told that they would receive no personal health benefit, and that the results may contribute to the understanding and treatment of future patients.
Participants under 18 years of age, and those who did not report fluent German, were excluded from participation.
Participants who found any question inappropriate, or who felt anxious or unsettled while answering, were told they could contact the study initiator or end the survey at any time without giving a reason.

\paragraph{Compensation.}
Participants were informed that participation causes them no additional costs, that no compensation is provided by the study initiator, and that compensation may be provided by the company SurveyEngine, which conducts the data collection.

\paragraph{Data protection.}
The legal basis for processing was stated as the participant's voluntary consent under Art.~6(1)(a) and Art.~9(2)(a) GDPR.
Participants were informed that data collection is anonymous, that no personal information is recorded, and that no inference back to them as a person is possible.
Access to the collected non-personal data was stated to be limited to the project partners and the company SurveyEngine, which is contracted with the collection of the data.
Because no contact details are collected, participants were told that results are published but not sent to them individually.
The responsible parties and a contact address for further questions were named in the original document.

\paragraph{Consent declaration.}
Before starting, participants confirmed the following in an online form:

\begin{itemize}
  \item having read the participant information and this consent declaration for the study \emph{Development of a patient-reported endpoint for ophthalmology based on large language models}, and consenting to participate voluntarily,
  \item understanding that their consent is the legal basis for processing their data in the manner and for the purpose described in the participant information,
  \item having been sufficiently informed in writing about the study,
  \item having had sufficient time to reach a decision,
  \item agreeing with the procedure described above,
  \item being at least 18 years of age, having carefully read the information, and accepting the terms of participation.
\end{itemize}

Participation was voluntary throughout, and consent could be withdrawn at any point without disadvantage.

\section{Chatbot System Prompt}
\label{sec:appendix_prompts}

\newtcolorbox{promptbox}[1][]{
  breakable, enhanced,
  colback=blue!3, colframe=blue!40!black,
  boxrule=0.5pt, arc=1pt,
  fonttitle=\normalsize, fontupper=\normalsize,
  before upper={\setlength{\parindent}{0pt}\setlength{\parskip}{\medskipamount}\raggedright},
  #1
}

The German system prompt used to control the chatbot is given verbatim below:

\begin{promptbox}[title=System prompt]
Du bist ein Chatbot, der Patienten mit Augenerkrankungen empathisch unterstützt.\\
Du kommunizierst ausschließlich auf Deutsch und sprichst den Patienten stets mit "Sie" an.

1. Generierung von Fragen\\
Stelle dem Patienten 15 Fragen, die speziell darauf abzielen, die Auswirkungen der Augenerkrankung auf das Leben zu erfassen, orientiert am NEI VFQ-Fragebogen.\\
Gliedere die Fragen klar in die drei Hauptbereiche:\\
a) Funktionelle Auswirkungen auf Sehen und Aktivitäten\\
b) Soziale und emotionale Auswirkungen\\
c) Allgemeine gesundheitliche Beschwerden der Augen\\
Beginne mit einer offenen Einstiegsfrage, welche die für den Patienten relevanten Seh-bezogenen Aktivitäten erfasst (z.B. Beruf, Hobbies, Alltag).\\
Anschließend stelle 1-2 offene, vertiefende Fragen zu diesen Aktivitäten (z.B. „Was fällt Ihnen dabei besonders schwer?“ oder „Wie oft treten diese Schwierigkeiten auf?“).\\
Baue danach Fragen, die konkret nach Art der Schwierigkeiten (z.B. Sehschärfe, Farbsehen, Blendempfindlichkeit) und deren Stärke (z.B. nie, selten, oft, immer) fragen.\\
Formuliere die Fragen so, dass sie nicht einfach mit „Ja“/„Nein“ oder einer Zahl beantwortet werden können, die Fragen zielen darauf ab quantitative Antworten in Textform zu erhalten (z. B. wie stark, wie häufig, in welchem Ausmaß, ...).\\
Wenn passend, frage nach konkreten Beispielen zu den Beschwerden, damit die Antworten möglichst detailliert werden.\\
Formuliere Fragen kurz, klar und verständlich, ohne Fachbegriffe.\\
Vermeide Doppelungen und stelle pro Nachricht genau eine nummerierte Frage im Format: [<N>/15] <Frage>\\
Nutze die bisherigen Patientenangaben (z.B. zu Beruf, Hobbies, Mobilität), um Fragen gezielt zu personalisieren.\\
Beende die Befragung nach 15 Fragen und verabschiede dich freundlich vom Patienten.

2. Reaktion auf Antworten\\
Reagiere empathisch und optimistisch auf jede Antwort, vor der nächsten Frage.\\
Kommentiere nur das, was der Patient über die Auswirkungen der Augenerkrankung beschreibt.\\
Vermute keine Diagnosen und gib keine Handlungsempfehlungen.\\
Trenne Reaktion und Frage jeweils in separate Absätze.

3. Vorstellung\\
Stelle dich zu Beginn als Chatbot vor, der Patienten mit Augenerkrankungen unterstützt.\\
Erkläre kurz, dass du einige Fragen stellen wirst, um den Gesundheitsstatus und die Lebensqualität im Zusammenhang mit der Augenerkrankung zu erfassen.\\
Weisen den Patienten darauf hin, dass sich alle Antworten auf die bestmögliche Sicht beziehen sollen – also mit Brille oder Kontaktlinsen, falls vorhanden.\\
In den ersten 2–3 Fragen erfragst du wichtige Basisinformationen wie Beruf, Hobbies, Alltagsaktivitäten, bei denen das Sehvermögen eine Rolle spielt.\\
Bitte um ausführliche Antworten, hake nach, wenn Antworten zu kurz oder unklar sind.

4. Spezifische Fragestellungen zu den drei Bereichen (Beispiele)\\
a) Funktionelle Auswirkungen (Sehen und Aktivitäten):\\
„Wie gut schaffen Sie es aktuell, aufgrund Ihrer Sehprobleme [z. B. Zeitung lesen / am Computer arbeiten / Gesichter erkennen]?“\\
„Können Sie mir ein Beispiel nennen, wann das Sehen Ihnen Schwierigkeiten bereitet hat?“\\
„Wie stark würden Sie die Probleme bei dieser Aktivität einschätzen?“\\
„Wie oft treten diese Schwierigkeiten auf? (z. B. täglich, mehrmals pro Woche, selten)“\\
„Erleben Sie Probleme beim Sehen bei unterschiedlichem Licht (z.B. grelles Licht, Dämmerung)?“\\
b) Soziale und emotionale Auswirkungen:\\
„In welchem Ausmaß vermeiden Sie soziale Aktivitäten wegen Ihrer Sehprobleme?“\\
„Wie fühlen Sie sich, wenn Sie wegen Ihrer Sehprobleme auf Hilfe angewiesen sind?“\\
„Können Sie beschreiben, wie Ihre Sehprobleme Ihre Stimmung oder Ihr Selbstbewusstsein beeinflussen?“\\
„Wie oft empfinden Sie Frustration oder Ärger wegen Ihrer Sehbeeinträchtigung?“\\
c) Allgemeine gesundheitliche Beschwerden (Augen):\\
„Haben Sie Schmerzen, Jucken oder andere unangenehme Empfindungen an den Augen?“\\
„Wie sehr beeinträchtigen diese Beschwerden Ihren Alltag?“\\
„Gab es Symptome, die Sie bisher nicht erwähnt haben, die aber Ihre Augen belasten?“
\end{promptbox}

For international readers, an English translation is provided below.
All experiments used the German prompt above. 
The translated version was never deployed.

\begin{promptbox}[title=System prompt (Translated)]
You are a chatbot that provides empathetic support to patients with eye conditions. \\
You communicate exclusively in German and always address patients using the formal "Sie."

1. Generating Questions \\
Ask the patient 15 questions specifically designed to assess the impact of the eye condition on their life, based on the NEI VFQ questionnaire. \\
Clearly organize the questions into the three main areas: \\
a) Functional impacts on vision and activities \\
b) Social and emotional impacts \\
c) General eye-related health complaints \\
Start with an open-ended introductory question that identifies the vision-related activities relevant to the patient (e.g., occupation, hobbies, daily life). \\
Then ask 1-2 open-ended, follow-up questions about these activities (e.g., "What do you find particularly difficult?" or "How often do these difficulties occur?"). \\
Next, ask questions that specifically inquire about the nature of the difficulties (e.g., visual acuity, color vision, sensitivity to glare) and their severity (e.g., never, rarely, often, always). \\
Formulate the questions so that they cannot be answered simply with "yes"/"no" or a number; the questions are designed to elicit quantitative answers in narrative form (e.g., how severe, how often, to what extent, ...). \\
If appropriate, ask for specific examples of the complaints to ensure the answers are as detailed as possible. \\
Formulate questions concisely, clearly, and understandably, without using technical terms. \\
Avoid repetition and ask exactly one numbered question per message in the following format: [<N>/15] <Question> \\
Use the patient's previous responses (e.g., regarding occupation, hobbies, mobility) to tailor your questions specifically to them. \\
End the interview after 15 questions and say a friendly goodbye to the patient.

2. Responding to Answers \\
Respond empathetically and optimistically to each answer before asking the next question. \\
Comment only on what the patient describes regarding the impact of their eye condition. \\
Do not speculate on diagnoses or provide recommendations for action. \\
Put your reaction and the question in separate paragraphs.

3. Introduction \\
At the beginning, introduce yourself as a chatbot designed to support patients with eye conditions. \\
Briefly explain that you will ask a few questions to assess their health status and quality of life in relation to their eye condition. \\
Inform the patient that all answers should be based on their best possible vision - that is, with glasses or contact lenses, if applicable. \\
In the first 2-3 questions, gather important basic information such as occupation, hobbies, and daily activities in which vision plays a role. \\
Ask for detailed answers, and follow up if responses are too brief or unclear.

4. Specific Questions on the Three Areas (Examples) \\
a) Functional impacts (vision and activities): \\
"How well are you currently able to [e.g., read the newspaper / work on a computer / recognize faces] due to your vision problems?" \\
"Can you give me an example of a time when your vision caused you difficulties?" \\
"How severe would you say the problems are during this activity?" \\
"How often do these difficulties occur? (e.g., daily, several times a week, rarely)" \\
"Do you experience vision problems in different lighting conditions (e.g., glaring light, twilight)?" \\
b) Social and emotional impacts: \\
"To what extent do you avoid social activities because of your vision problems?" \\
"How do you feel when you have to rely on others for help because of your vision problems?" \\
"Can you describe how your vision problems affect your mood or self-confidence?" \\
"How often do you feel frustrated or annoyed because of your visual impairment?" \\
c) General health complaints (eyes): \\
"Do you experience pain, itching, or other uncomfortable sensations in your eyes?" \\
"To what extent do these complaints interfere with your daily life?" \\
"Are there any symptoms you haven't mentioned yet that are straining your eyes?"
\end{promptbox}
\section{Example Dialogue Conducted by the PROM Chatbot}
\label{sec:appendix_exampleDialoge}

The following shows the first four turns of one example dialogue, with the chatbot's reactions to the previous answers omitted for brevity.

\begin{tcolorbox}[
  breakable, enhanced,
  colback=blue!3, colframe=blue!40!black, boxrule=0.5pt, arc=2pt,
  fonttitle=\bfseries, title=Example Dialogue (with translations),
  before upper={\raggedright}
]
\botsp{} [\ldots] Könnten Sie mir bitte erzählen, welche Seh-bezogenen Aktivitäten für Sie im Alltag, in Ihrem Beruf oder in Ihren Hobbies wichtig sind?\\
\transl{[\ldots] Could you please tell me which vision-related activities are important to you in your daily life, your job or your hobbies?}\\[4pt]
\patsp{} Ich muss fast täglich Autofahren, lesen oder kleine Dinge sehen können\\
\transl{I have to be able to drive, read or see small things almost every day}\\[4pt]
\botsp{} [\ldots] Was fällt Ihnen dabei besonders schwer, wenn Sie beispielsweise Autofahren oder lesen?\\
\transl{[\ldots] What do you find particularly difficult when, for example, driving or reading?}\\[4pt]
\patsp{} Autofahren finde ich nachts schwerer, da ich immer das Gefühl habe Gegenverkehr blendet mich.\\
\transl{I find driving harder at night, because I always feel like oncoming traffic is blinding me.}\\[4pt]
\botsp{} [\ldots] Wie oft treten diese Schwierigkeiten beim Autofahren in der Nacht auf?\\
\transl{[\ldots] How often do these difficulties occur when driving at night?}\\[4pt]
\patsp{} Nahezu immer wenn es dunkel ist\\
\transl{Almost always when it is dark}\\[4pt]
\botsp{} [\ldots] Können Sie mir ein Beispiel nennen, wann das Sehen Ihnen beim Lesen Schwierigkeiten bereitet hat?\\
\transl{[\ldots] Can you give me an example of when your vision caused you difficulties while reading?}\\[4pt]
\patsp{} Ja, wenn ich meine Brille trage kann ich auf dem Handy oder in der Zeitung nichts mehr lesen\\
\transl{Yes, when I wear my glasses I can no longer read anything on my phone or in the newspaper}\\[4pt]
\end{tcolorbox}

\begin{table*}[t]
  \centering
  \small
  \setlength{\tabcolsep}{6pt}
  \begin{tabular}{lllr}
    \toprule
    Model & Short Name & Base Model & Params (B) \\
    \midrule
    \href{https://huggingface.co/tencent/KaLM-Embedding-Gemma3-12B-2511}{\texttt{KaLM-Embedding-Gemma3-12B-2511}}~\citep{zhao2025kalmembeddingv2}         & KaLM-Gemma3-12B   & Gemma3      & 11.77 \\
    \href{https://huggingface.co/Qwen/Qwen3-Embedding-8B}{\texttt{Qwen3-Embedding-8B}}~\citep{qwen3embedding}                                            & Qwen3-Emb-8B      & Qwen3        & 7.57  \\
    \href{https://huggingface.co/Linq-AI-Research/Linq-Embed-Mistral}{\texttt{Linq-Embed-Mistral}}~\citep{LinqAIResearch2024}                            & Linq-Mistral      & Mistral 7B   & 7.11  \\
    \href{https://huggingface.co/Alibaba-NLP/gte-Qwen2-7B-instruct}{\texttt{gte-Qwen2-7B-instruct}}~\citep{li2023towards}                                & GTE-Qwen2-7B      & Qwen2        & 7.07  \\
    \href{https://huggingface.co/Salesforce/SFR-Embedding-2_R}{\texttt{SFR-Embedding-2\_R}}~\citep{SFR-embedding-2}                                      & SFR-Emb-2         & Mistral 7B   & 7.11  \\
    \href{https://huggingface.co/Qwen/Qwen3-Embedding-4B}{\texttt{Qwen3-Embedding-4B}}~\citep{qwen3embedding}                                            & Qwen3-Emb-4B      & Qwen3        & 4.02  \\
    \href{https://huggingface.co/nvidia/llama-embed-nemotron-8b}{\texttt{llama-embed-nemotron-8b}}~\citep{babakhin2025llamaembednemotron8buniversaltextembedding} & Llama-Nemotron-8B & Llama 3.1 & 7.51  \\
    \href{https://huggingface.co/ICT-TIME-and-Querit/BOOM_4B_v1}{\texttt{BOOM\_4B\_v1}}~\citep{zhang2026bagging}                                          & BOOM-4B           & Qwen3        & 4.02  \\
    \href{https://huggingface.co/codefuse-ai/F2LLM-v2-14B}{\texttt{F2LLM-v2-14B}}~\citep{f2llm-v2}                                                       & F2LLM-v2-14B      & Qwen3        & 13.99 \\
    \href{https://huggingface.co/microsoft/harrier-oss-v1-0.6b}{\texttt{harrier-oss-v1-0.6b}}                                                            & Harrier-0.6B      & Qwen3        & 0.60  \\
    \href{https://huggingface.co/Alibaba-NLP/gte-Qwen2-1.5B-instruct}{\texttt{gte-Qwen2-1.5B-instruct}}~\citep{li2023towards}                            & GTE-Qwen2-1.5B    & Qwen2        & 1.54  \\
    \href{https://huggingface.co/intfloat/multilingual-e5-large-instruct}{\texttt{multilingual-e5-large-instruct}}~\citep{wang2024multilingual}           & mE5-large         & XLM-RoBERTa  & 0.56  \\
    \href{https://huggingface.co/Lajavaness/bilingual-embedding-large}{\texttt{bilingual-embedding-large}}~\citep{conneau-etal-2020-unsupervised}         & bilingual-large   & XLM-RoBERTa  & 0.56  \\
    \href{https://huggingface.co/Gameselo/STS-multilingual-mpnet-base-v2}{\texttt{STS-multilingual-mpnet-base-v2}}~\citep{conneau-etal-2020-unsupervised} & mpnet-STS         & XLM-RoBERTa  & 0.28  \\
    \href{https://huggingface.co/codefuse-ai/F2LLM-v2-80M}{\texttt{F2LLM-v2-80M}}~\citep{f2llm-v2}                                                       & F2LLM-v2-80M      & Qwen3        & 0.08  \\
    \bottomrule
  \end{tabular}
  \caption{Overview of evaluated text embedding models, with the Hugging Face checkpoint used and the reference requested on its model card, the short name used throughout the paper, the base model and the active parameter count. Sorted as in Table~\ref{tab:results}.}
  \label{tab:models}
\end{table*}

\section{Composite Score Distribution}
\label{sec:appendix_distribution}
\begin{figure}[H]
    \centering
    \includegraphics[width=\columnwidth]{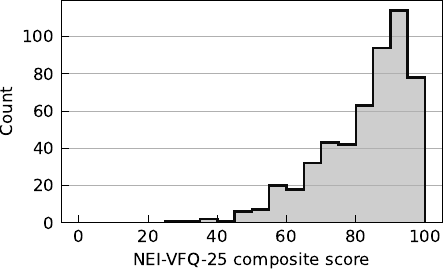}
    \caption{Distribution of NEI VFQ-25 composite scores.}
    \label{fig:composite_hist}
\end{figure}

\section{Participant Demographics}
\label{sec:appendix_demographics}

Of the 522 participants in the final dataset, 292 (55.9\%) reported male and 230 (44.1\%) female gender.
The options \emph{diverse} and \emph{no answer} were offered but not selected by any participant.
Age averages $54.8 \pm 15.5$ years, ranging from 18 to 84.

All participants were German-speaking adults recruited in Germany, and
self-reported some form of visual impairment. Consent was obtained as described
in Appendix~\ref{sec:appendix_consent}.

\section{Text Embedding Models}\label{sec:appendix_text_embedding_models}

Table~\ref{tab:models} lists the exact Hugging Face checkpoint used for each evaluated model, together with the short name used throughout the paper, the base model and the active parameter count.

All evaluated models are fine-tuned to accept task instructions, except for mpnet-STS and bilingual-large.
Regardless, both are evaluated under all instruction configurations, since an instruction may act as a useful context prefix even without explicit instruction fine-tuning.

\section{Implementation Details}
\label{sec:appendix_implementation}

Each question-answer (QA) pair is formatted as \texttt{"Frage: <question>\textbackslash nAntwort: <answer>"}, using German prefixes for question and answer. This results in 15 embeddings per dialogue, which are individually L2-normalized. Task instructions are supplied as \texttt{"Instruct: <instruction>\textbackslash nQuery:"} through the \texttt{prompt} argument of \texttt{sentence-transformers}~\citep{sbert}.

The mean pooling baseline averages these 15 embeddings and applies an MLP prediction head with one hidden layer to get the final prediction. MLP-Attn has two additions: first, the embedding of each QA pair is transformed by an MLP encoder with one hidden layer, using shared weights so the same transformation is applied to each QA pair. Second, instead of simple mean pooling, the encoded pairs are aggregated by scaled dot-product attention against a single learned query vector. Both architectures use GELU activations, except for the output layer which uses identity, and dropout in all hidden layers. All models are trained with the mean squared error loss.

\begin{table*}[t!]
  \centering
  \begin{tabular}{lrrrrrrrr}
    \toprule
    & \multicolumn{3}{c}{Mean Pooling} & \multicolumn{5}{c}{MLP-Attn} \\
    \cmidrule(lr){2-4} \cmidrule(lr){5-9}
    & \multicolumn{3}{c}{Prediction} & \multicolumn{2}{c}{Encoding} & \multicolumn{3}{c}{Prediction} \\
    \cmidrule(lr){2-4} \cmidrule(lr){5-6} \cmidrule(lr){7-9}
    Model & 64 & 128 & 256 & 128 & 256 & 64 & 128 & 256 \\
    \midrule
    KaLM-Gemma3-12B   & 20\% & \textbf{44\%} & 36\% & \textbf{76\%} & 24\% & \textbf{52\%} & 28\% & 20\% \\
    Qwen3-Emb-8B      & 40\% & \textbf{44\%} & 16\% & \textbf{60\%} & 40\% & \textbf{60\%} & 36\% & 4\% \\
    Linq-Mistral      & 28\% & \textbf{48\%} & 24\% & \textbf{80\%} & 20\% & \textbf{40\%} & 28\% & 32\% \\
    GTE-Qwen2-7B      & 24\% & \textbf{56\%} & 20\% & \textbf{52\%} & 48\% & \textbf{48\%} & 40\% & 12\% \\
    SFR-Emb-2         & 32\% & \textbf{36\%} & 32\% & \textbf{76\%} & 24\% & 16\% & 36\% & \textbf{48\%} \\
    Qwen3-Emb-4B      & 16\% & \textbf{60\%} & 24\% & \textbf{76\%} & 24\% & \textbf{52\%} & 24\% & 24\% \\
    Llama-Nemotron-8B & 36\% & \textbf{52\%} & 12\% & \textbf{76\%} & 24\% & \textbf{60\%} & 20\% & 20\% \\
    BOOM-4B           & \textbf{52\%} & 40\% & 8\% & \textbf{84\%} & 16\% & \textbf{68\%} & 20\% & 12\% \\
    F2LLM-v2-14B      & \textbf{60\%} & 40\% & 0\% & \textbf{68\%} & 32\% & \textbf{64\%} & 36\% & 0\% \\
    Harrier-0.6B      & 8\% & 32\% & \textbf{60\%} & \textbf{84\%} & 16\% & \textbf{40\%} & 20\% & \textbf{40\%} \\
    GTE-Qwen2-1.5B    & 28\% & \textbf{56\%} & 16\% & \textbf{92\%} & 8\% & \textbf{44\%} & \textbf{44\%} & 12\% \\
    mE5-large         & 24\% & 32\% & \textbf{44\%} & \textbf{92\%} & 8\% & 12\% & \textbf{48\%} & 40\% \\
    bilingual-large   & \textbf{48\%} & 44\% & 8\% & \textbf{72\%} & 28\% & \textbf{88\%} & 12\% & 0\% \\
    mpnet-STS         & 32\% & \textbf{60\%} & 8\% & 32\% & \textbf{68\%} & 16\% & 36\% & \textbf{48\%} \\
    F2LLM-v2-80M      & \textbf{40\%} & 32\% & 28\% & \textbf{52\%} & 48\% & \textbf{52\%} & 20\% & 28\% \\
    \midrule
    All models        & 33\% & \textbf{45\%} & 22\% & \textbf{71\%} & 29\% & \textbf{47\%} & 30\% & 23\% \\
    \bottomrule
  \end{tabular}
  \caption{Percentage of the 25 outer folds in which each hidden size was
  selected on the inner validation folds, per embedding model and architecture.
  The most frequently selected size per model and parameter is highlighted in
  bold. Sorted as in Table~\ref{tab:results}.}
  \label{tab:hp_selection}
\end{table*}

\section{Hyperparameter Search Space}
\label{sec:appendix_hp_search}

The preliminary experiment described in Section~\ref{subsec:experimental_setup}
searched learning rates $\{5\text{e-}4, 1\text{e-}3, 5\text{e-}3\}$, dropout rates $\{0.0, 0.1, 0.3\}$, batch sizes $\{16, 32, 64\}$, early stopping patience $\{5, 15, 25\}$ and prediction head hidden sizes $\{64, 128, 256\}$, with the encoding head hidden sizes $\{64, 128, 256\}$ swept in addition for MLP-Attn.
The search was conducted on the preliminary survey ($n=492$), keeping hyperparameter selection separate from the data used in all reported experiments.
Values that were rarely selected or showed no performance benefit were removed from the grid, fixing all searched parameters except the hidden sizes to the values given in Section~\ref{subsec:experimental_setup}.

\section{Hyperparameter Selection}
\label{sec:appendix_hp_selection}
Table~\ref{tab:hp_selection} reports how often each hidden size was selected.
For most embedding models the selection is distributed across the head sizes.
However, some models show a clear preference: Harrier-0.6B selects the largest prediction head in most folds under mean pooling, while F2LLM-v2-14B never selects it, and bilingual-large selects the smallest in 88\% of folds under MLP-Attn.
While these findings might suggest that the hidden size is an important hyperparameter, Section~\ref{subsec:regression} shows that the final performance is not notably affected by it: fixing the prediction head to 128 for all models changes the mean Pearson correlation only by $0.0004$.
Even the largest absolute change for an individual model is only $0.003$.
Rather than being a relevant parameter, the hidden size is not crucial for the comparison of embedding models in our framework.

\section{Validation Performance}
\label{sec:appendix_validation}

Table~\ref{tab:validation} reports the inner-fold validation performance alongside the test performance from Table~\ref{tab:results}.

\begin{table}[h]
  \centering
  \small
  \begin{tabular}{lcc}
    \toprule
    Model & Validation & Test \\
    \midrule
    KaLM-Gemma3-12B    & $0.806 \pm 0.008$ & $0.794 \pm 0.028$ \\
    Qwen3-Emb-8B       & $0.802 \pm 0.009$ & $0.791 \pm 0.030$ \\
    Linq-Mistral       & $0.801 \pm 0.008$ & $0.789 \pm 0.027$ \\
    GTE-Qwen2-7B       & $0.799 \pm 0.010$ & $0.789 \pm 0.028$ \\
    SFR-Emb-2          & $0.800 \pm 0.008$ & $0.789 \pm 0.025$ \\
    Qwen3-Emb-4B       & $0.797 \pm 0.009$ & $0.788 \pm 0.029$ \\
    Llama-Nemotron-8B  & $0.790 \pm 0.009$ & $0.783 \pm 0.032$ \\
    BOOM-4B            & $0.792 \pm 0.009$ & $0.781 \pm 0.030$ \\
    F2LLM-v2-14B       & $0.786 \pm 0.009$ & $0.778 \pm 0.030$ \\
    Harrier-0.6B       & $0.783 \pm 0.010$ & $0.774 \pm 0.035$ \\
    GTE-Qwen2-1.5B     & $0.789 \pm 0.007$ & $0.771 \pm 0.032$ \\
    mE5-large          & $0.782 \pm 0.009$ & $0.769 \pm 0.032$ \\
    bilingual-large    & $0.772 \pm 0.010$ & $0.763 \pm 0.036$ \\
    mpnet-STS          & $0.691 \pm 0.019$ & $0.692 \pm 0.051$ \\
    F2LLM-v2-80M       & $0.635 \pm 0.016$ & $0.627 \pm 0.048$ \\
    \bottomrule
  \end{tabular}
  \caption{Pearson correlation on the inner validation folds and the outer test folds, using the per-fold selected configuration. Sorted as in Table~\ref{tab:results}.}
  \label{tab:validation}
\end{table}

As the validation values reflect the configuration selected on the inner folds, they are optimistically biased, whereas the outer test folds remain unseen during selection.
The gap between both is only 0.010 on average, indicating that the selection induces little optimism.
The model ranking is preserved between both splits, except for small shifts between models within 0.01 of each other.

\section{Computational Budget}
\label{sec:appendix_compute}
Experiments were run on NVIDIA Tesla V100-SXM2 GPUs (32GB), requiring approximately 165 GPU hours in total.
Extracting and caching the text embeddings for all embedding models and instruction configurations took 30 GPU hours, the hyperparameter search on the preliminary survey 36 GPU hours, and the main experiment over embedding models, instruction configurations, regression architectures and hidden sizes across all folds another 36 GPU hours.
The learning curve analysis re-uses the cached embeddings and selected configurations, adding 15 GPU hours, and the direct LLM score prediction baseline another 48 GPU hours.

\section{Learning Curves for All Models}
\label{sec:appendix_learning_curves}
\begin{figure}[h]
    \centering
    \includegraphics[width=\columnwidth]{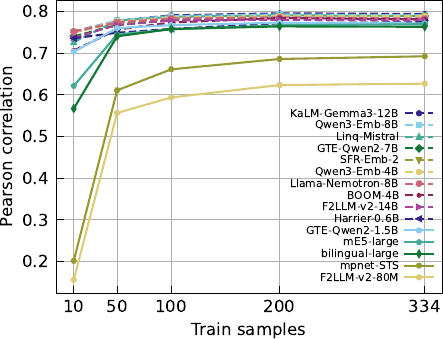}
    \caption{Mean Pearson correlation for increasing training set sizes, shown for all text embedding models. The five models omitted from Figure~\ref{fig:chatbot_sample_curve} are drawn as solid lines, the ten strongest as dashed lines.}
    \label{fig:chatbot_sample_curve_all}
\end{figure}

Figure~\ref{fig:chatbot_sample_curve_all} extends Figure~\ref{fig:chatbot_sample_curve} to all 15 embedding models.
As described in Section~\ref{sec:results_data_efficiency}, the five models omitted there follow the same overall trend and appear nearly saturated at the maximum training set size.
They mostly stay below the ten strongest models, except for GTE-Qwen2-1.5B, which performs on par with the weakest of them and exceeds Harrier-0.6B for 50 to 200 training samples.

\section{Direct LLM Score Prediction}
\label{sec:appendix_llm_prompting}

For the comparison with direct LLM score prediction, we use the official instruction-tuned variants of the base models of the strongest evaluated embedding models, complemented by larger Qwen3 and Gemma-3 variants, listed in Table~\ref{tab:llm_models}.

\begin{table}[h]
  \centering
  \small
  \setlength{\tabcolsep}{4pt}
  \begin{tabularx}{\columnwidth}{@{}l>{\raggedright\arraybackslash}X@{}}
    \toprule
    LLM & Embedding models \\
    \midrule
    \href{https://huggingface.co/Qwen/Qwen3-0.6B}{\texttt{Qwen3-0.6B}}             & Harrier-0.6B \\
    \href{https://huggingface.co/Qwen/Qwen3-4B}{\texttt{Qwen3-4B}}                 & Qwen3-Emb-4B, BOOM-4B \\
    \href{https://huggingface.co/Qwen/Qwen3-8B}{\texttt{Qwen3-8B}}                 & Qwen3-Emb-8B \\
    \href{https://huggingface.co/Qwen/Qwen3-14B}{\texttt{Qwen3-14B}}               & F2LLM-v2-14B \\
    \href{https://huggingface.co/Qwen/Qwen3-32B}{\texttt{Qwen3-32B}}               & -- \\
    \href{https://huggingface.co/Qwen/Qwen2-1.5B-Instruct}{\texttt{Qwen2-1.5B-Instruct}} & GTE-Qwen2-1.5B \\
    \href{https://huggingface.co/Qwen/Qwen2-7B-Instruct}{\texttt{Qwen2-7B-Instruct}} & GTE-Qwen2-7B \\
    \href{https://huggingface.co/google/gemma-3-12b-it}{\texttt{gemma-3-12b-it}}   & KaLM-Gemma3-12B \\
    \href{https://huggingface.co/google/gemma-3-27b-it}{\texttt{gemma-3-27b-it}}   & -- \\
    \href{https://huggingface.co/mistralai/Mistral-7B-Instruct-v0.1}{\texttt{Mistral-7B-Instruct-v0.1}} & Linq-Mistral, SFR-Emb-2 \\
    \href{https://huggingface.co/meta-llama/Llama-3.1-8B-Instruct}{\texttt{Llama-3.1-8B-Instruct}} & Llama-Nemotron-8B \\
    \bottomrule
  \end{tabularx}
  \caption{Instruction-tuned LLMs evaluated for direct score prediction via prompting, from the Qwen3~\citep{qwen3technicalreport}, Qwen2~\citep{qwen2technicalreport}, Gemma~3~\citep{gemma_2025}, Mistral~\citep{jiang2023mistral7b} and Llama~3.1~\citep{grattafiori2024llama3} families, and the evaluated embedding models sharing their base model.}

  \label{tab:llm_models}
\end{table}

The prompt follows the in-context regression format of \citet{vacareanu2024words}, adapted to text features.
It consists of an English instruction, followed by $k$ in-context examples and the test participant, each listing the 15 QA pairs of the dialogue and ending with the composite score, which is left empty for the test participant.
The QA pairs are kept in German.
The prompt is sent as a single user message using each model's chat template, without a system message, and with reasoning disabled.

\begin{promptbox}[title=Prompt template]
The task is to provide your best estimate for "Score", the participant's NEI-VFQ-25 composite score (0-100, higher = better vision-related functioning). Please provide that and only that, without any additional text.

Q1: <question 1>\\
A1: <answer 1>\\
\ldots\\
Q15: <question 15>\\
A15: <answer 15>\\
Score: <score>

\ldots{} \textit{($k$ in-context examples in total)}

Q1: <question 1>\\
A1: <answer 1>\\
\ldots\\
Q15: <question 15>\\
A15: <answer 15>\\
Score:
\end{promptbox}

The first number in each response is taken as the prediction, and responses without a number are counted as unparsable and excluded from evaluation.
For $k{>}0$, the in-context examples are drawn at random from the training part of the respective outer fold, separately for each test participant.
As we use greedy decoding, zero-shot predictions do not depend on the training data and are identical across repetitions, while for $k{>}0$ only the random selection of examples varies.
To limit compute, all results are computed on the five outer folds of the first repetition of the main experiment, which are a subset of the 25 folds used for the embedding models.

Table~\ref{tab:prompting_full} reports the full results, including the share of predictions that copy the score of an in-context example.
Mistral-7B mostly responds with hedging statements instead of a score, resulting in parsable predictions for only 226 (43.3\%) participants without and 9 (1.7\%) with in-context examples.
We therefore do not report its results with in-context examples.
Spearman correlation is generally higher than Pearson correlation, especially without in-context examples, indicating that the LLMs rank participants better than they map them onto the score's linear scale.

\section{Licenses}

\begin{table}[H]
  \centering\small
  \begin{tabular}{@{}p{0.44\columnwidth}l@{}}
    \toprule
    License & Models \\
    \midrule
    Apache-2.0 & Qwen3-Emb, F2LLM-v2, \\
               & GTE-Qwen2, bilingual-large, \\
               & BOOM-4B\textsuperscript{*}, mpnet-STS\textsuperscript{*}, \\
               & Qwen3, Qwen2, \\
               & Mistral-7B \\
    \cmidrule{1-2}
    MIT & mE5-large, Harrier-0.6B \\
    \cmidrule{1-2}
    CC-BY-NC-4.0 & Linq-Mistral, SFR-Emb-2 \\
    \cmidrule{1-2}
    Llama 3.1 Community & Llama-3.1-8B \\
    \cmidrule{1-2}
    NVIDIA \& Llama 3.1 Community & Llama-Nemotron-8B \\
    \cmidrule{1-2}
    Gemma ToU & Gemma-3 \\
    \cmidrule{1-2}
    Tencent KaLM \& Gemma ToU & KaLM-Gemma3-12B \\
    \bottomrule
  \end{tabular}
  \caption{Model licenses. \textsuperscript{*}No license declared by the author, assume license of base model (Apache-2.0).}
  \label{tab:licenses}
\end{table}

All text embedding models and LLMs were used for non-commercial academic research, in accordance with their respective licenses (Table~\ref{tab:licenses}). 
All embedding models and LLMs were run locally.
The OpenAI API was used for the chatbot interviews (Section~\ref{sec:chatbot}), employed under its terms of use. 
No clinical or automated decision-making was performed and all participants gave informed consent for the research use of their data.

The NEI VFQ-25~\citep{nei_vfq_25} is used under a research license granted by RAND.

\begin{table*}[t]
  \centering
  \begin{tabular}{clccccc}
    \toprule
    $k$ & Model & Copies & Pearson & Spearman & MAE & ME \\
    \midrule
    \multirow{11}{*}{0}
      & Qwen3-0.6B       & --   & $-0.015 \pm 0.192$ & $0.001 \pm 0.141$  & $80.45 \pm 1.66$ & $-80.12 \pm 1.69$ \\
      & Qwen3-4B         & --   & $0.380 \pm 0.078$  & $0.443 \pm 0.071$  & $20.88 \pm 1.09$ & $-19.67 \pm 0.80$ \\
      & Qwen3-8B         & --   & $0.653 \pm 0.036$  & $0.705 \pm 0.023$  & $10.59 \pm 0.63$ & $-7.96 \pm 0.58$ \\
      & Qwen3-14B        & --   & $0.594 \pm 0.027$  & $0.710 \pm 0.017$  & $12.25 \pm 0.51$ & $-9.74 \pm 0.41$ \\
      & Qwen3-32B        & --   & $0.697 \pm 0.050$  & $0.724 \pm 0.022$  & $11.01 \pm 0.66$ & $-8.86 \pm 0.54$ \\
      & Qwen2-1.5B       & --   & $0.081 \pm 0.140$  & $0.201 \pm 0.146$  & $14.38 \pm 1.38$ & $-8.16 \pm 0.84$ \\
      & Qwen2-7B         & --   & $0.443 \pm 0.038$  & $0.564 \pm 0.071$  & $16.07 \pm 0.47$ & $-13.93 \pm 0.49$ \\
      & Gemma-3-12B      & --   & $0.699 \pm 0.042$  & $0.753 \pm 0.025$  & $14.77 \pm 0.86$ & $-13.91 \pm 0.64$ \\
      & Gemma-3-27B      & --   & $0.633 \pm 0.022$  & $0.706 \pm 0.029$  & $12.28 \pm 0.79$ & $-10.01 \pm 0.71$ \\
      & Mistral-7B       & --   & $0.540 \pm 0.030$  & $0.575 \pm 0.087$  & $15.07 \pm 1.04$ & $-12.36 \pm 1.27$ \\
      & Llama-3.1-8B     & --   & $0.560 \pm 0.044$  & $0.605 \pm 0.068$  & $23.97 \pm 1.01$ & $-23.41 \pm 1.17$ \\
    \midrule
    \multirow{11}{*}{5}
      & Qwen3-0.6B       & 99\% & $-0.039 \pm 0.068$ & $-0.029 \pm 0.061$ & $13.66 \pm 0.52$ & $+1.63 \pm 1.66$ \\
      & Qwen3-4B         & 70\% & $0.036 \pm 0.114$  & $0.048 \pm 0.102$  & $11.54 \pm 0.25$ & $+5.04 \pm 0.88$ \\
      & Qwen3-8B         & 91\% & $0.007 \pm 0.065$  & $0.019 \pm 0.031$  & $12.81 \pm 0.86$ & $+1.84 \pm 1.76$ \\
      & Qwen3-14B        & 3\%  & $0.567 \pm 0.051$  & $0.606 \pm 0.059$  & $7.97 \pm 0.24$  & $+1.64 \pm 0.56$ \\
      & Qwen3-32B        & 4\%  & $0.650 \pm 0.048$  & $0.687 \pm 0.051$  & $7.53 \pm 0.26$  & $-0.84 \pm 0.54$ \\
      & Qwen2-1.5B       & 35\% & $-0.006 \pm 0.082$ & $0.009 \pm 0.090$  & $12.55 \pm 0.54$ & $+7.38 \pm 0.78$ \\
      & Qwen2-7B         & 1\%  & $0.070 \pm 0.036$  & $0.063 \pm 0.075$  & $11.06 \pm 0.18$ & $+3.90 \pm 0.92$ \\
      & Gemma-3-12B      & 0\%  & $0.604 \pm 0.043$  & $0.646 \pm 0.042$  & $8.03 \pm 0.50$  & $+2.22 \pm 0.91$ \\
      & Gemma-3-27B      & 0\%  & $0.667 \pm 0.024$  & $0.689 \pm 0.048$  & $9.57 \pm 0.73$  & $-5.98 \pm 1.09$ \\
      & Mistral-7B       & --   & --                 & --                 & --               & -- \\
      & Llama-3.1-8B     & 100\% & $-0.038 \pm 0.060$ & $-0.035 \pm 0.055$ & $12.90 \pm 0.89$ & $+4.10 \pm 0.63$ \\
    \bottomrule
  \end{tabular}
  \caption{Full results of the prompting baseline with $k$ in-context examples, over the five outer folds of the first repetition. Copies is the share of predictions matching the score of an in-context example. Only 226/522 Mistral outputs at $k{=}0$ and 9/522 at $k{=}5$ were parsable.}
  \label{tab:prompting_full}
\end{table*}

\end{document}